\documentclass[letterpaper]{article} % DO NOT CHANGE THIS
\usepackage{aaai2027} % DO NOT CHANGE THIS
\usepackage[hyphens]{url} % DO NOT CHANGE THIS
\usepackage{graphicx} % DO NOT CHANGE THIS
\usepackage{natbib} % DO NOT CHANGE THIS
\usepackage{caption} % DO NOT CHANGE THIS
\usepackage{amsmath}
\usepackage{amssymb}
\usepackage{booktabs}

\newcommand{\benchname}{\textsc{LadderTox}}

\title{LadderTox: Selective Context Acquisition for Data-Minimizing Inference in AI-Assisted Moderation}
\author{
    Yining Wang\textsuperscript{\rm 1},
    Luwei Xiao\textsuperscript{\rm 2,\ensuremath{\dagger}},
    Stephan Linzbach\textsuperscript{\rm 1},
    Philipp Mayr\textsuperscript{\rm 1},
    Erik Cambria\textsuperscript{\rm 2}
}
\affiliations{
    \textsuperscript{\rm 1}GESIS -- Leibniz Institute for the Social Sciences, Germany\\
    \textsuperscript{\rm 2}Nanyang Technological University, Singapore\\
    Yining.Wang@gesis.org, louisshaw008@gmail.com, cambria@ntu.edu.sg
}

\begin{document}
\maketitle
\begingroup
\renewcommand{\thefootnote}{\fnsymbol{footnote}}
\footnotetext[2]{Corresponding author.}
\endgroup
\begin{abstract}

Moderating comments on video-sharing platforms is challenging because their meaning may depend on the parent video. Providing additional context for every decision increases the amount of user-generated content processed without consistently improving agreement with human judgments. We formulate context-dependent moderation as a selective context acquisition problem over three nested evidence levels: comment text, text with parent-video metadata, and text with metadata and a thumbnail. We introduce \benchname{}, a benchmark of 2{,}600 YouTube comments with 15{,}900 human judgments and 39{,}000 responses from five open-weight multimodal models. We develop two routing methods: a Value Router that learns from individual human annotations when additional context can improve agreement, and a Peer Disagreement Gate that uses a second model to guide evidence acquisition without determining the final label. Our results show that (1) parent-video context changes human judgments in both directions and can reverse earlier interpretations; (2) metadata improves agreement with human judgments across all five models, whereas thumbnails help some models and hurt others; and (3) on held-out samples, the Value Router improves agreement over a learned baseline router by 0.78 percentage points while reducing metadata acquisition and the average number of model calls. The Peer Disagreement Gate improves agreement by 3.60 percentage points over a baseline that acquires context when the moderating model reports ambiguity, but requires more contextual information and model calls. These findings establish selective context acquisition as a basis for evidence-aware, data-minimizing, and auditable AI-assisted moderation.

\end{abstract}

\begin{links}
    \link{Code}{https://github.com/yiniwa/LadderTox}
\end{links}

\begin{figure}[t]
\centering
\includegraphics[width=\columnwidth]{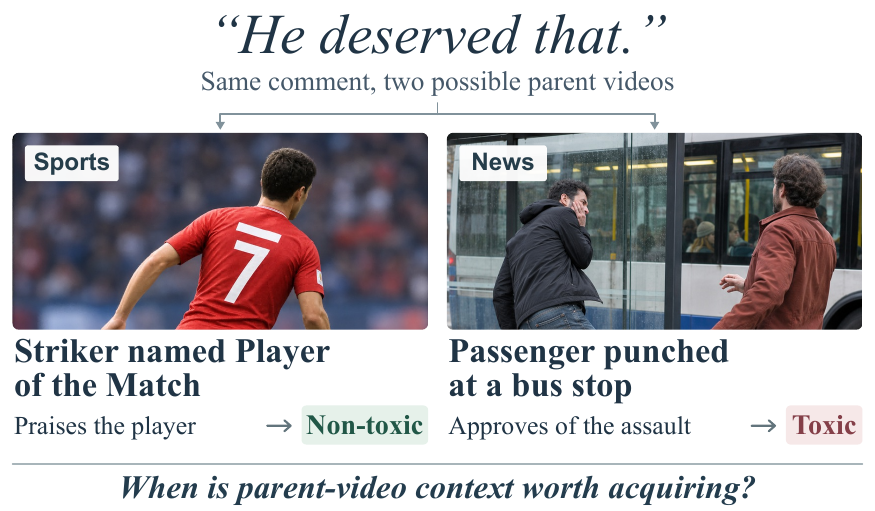}
\caption{Two possible contexts for the same comment.}
\label{fig:context_example}
\end{figure}

\section{Introduction}
\label{sec:introduction}

Algorithmic moderation shapes participation in online spaces and the visibility of expression \cite{gorwa2020algorithmic}. Depending on the parent video, ``he deserved that'' can praise a sporting victory or endorse punishment (Figure~\ref{fig:context_example}). Context can change toxicity judgments \cite{pavlopoulos2020toxicity,xenos2021context}. However, multimodal benchmarks typically treat available modalities as fixed inputs \cite{kiela2020hateful,jo2025metaharm,xiao2024vanessa,xiao2025exploring}. In our setting, the comment is the moderation target, while the parent video provides supporting evidence for its interpretation. Our work investigates \emph{when} to acquire additional context, rather than how to combine all available modalities.

Providing parent-video context for every comment increases access to user-generated content without necessarily improving agreement with human judgments. We formulate moderation as \emph{selective context acquisition} over three nested evidence levels: comment text, text with parent-video metadata, and text with metadata and a thumbnail. At the first two levels, a controller decides whether to return the current judgment or acquire additional evidence. We use \emph{data-minimizing inference} to describe this approach, in which parent-video context is accessed only when requested by the controller.

We ask three research questions:
\textbf{RQ1:} How often, and in which directions, does parent-video context change human moderation judgments?
\textbf{RQ2:} Does additional context consistently improve model agreement with human judgments across evidence levels and multimodal models?
\textbf{RQ3:} Can selective acquisition improve agreement with human judgments while limiting context access and model calls?

\begin{figure*}[t]
\centering
\includegraphics[width=\textwidth]{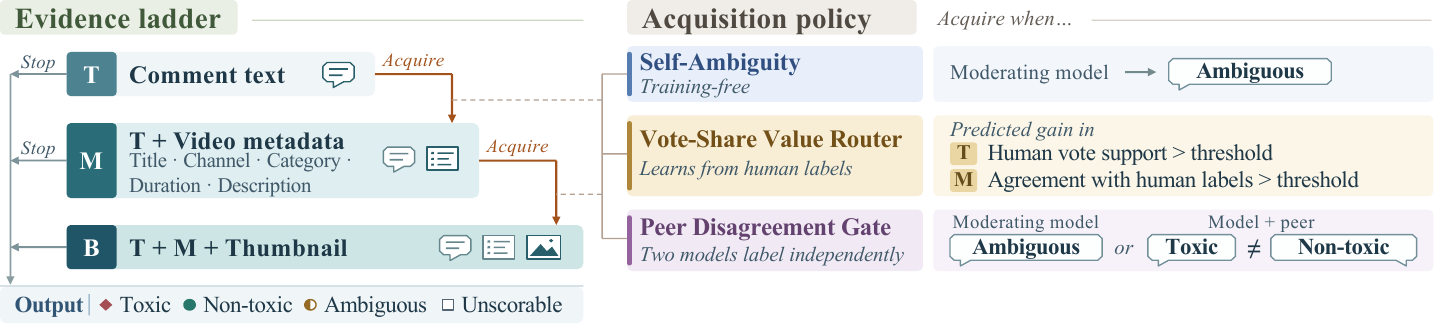}
\caption{Selective context acquisition in \benchname{}.
The moderating model returns its label at the stopping level.}
\label{fig:controller_families}
\end{figure*}

We study these questions with \benchname{}, a benchmark of 2{,}600 comments drawn from a longitudinal frame of 42{,}648 YouTube comments that were publicly accessible at initial collection and unavailable at follow-up. It contains 15{,}900 primary human judgments and 39{,}000 responses from five open-weight multimodal models across the three evidence levels. Five comment- and video-disjoint samples are used to study context effects, develop acquisition policies, and evaluate them on held-out data. Two of these samples provide independent confirmation evaluations with 7{,}000 paired model--comment decisions. Figure~\ref{fig:controller_families} summarizes the framework.

Our results show that additional context can change human judgments in either direction and does not consistently improve model agreement. Among comments in the representative probability sample with defined labels at all three evidence levels, a weighted 6.4\% receive different labels under the text and full evidence conditions, while another 4.3\% change labels after metadata is added but return to their original labels after the thumbnail is shown. Across models, metadata improves agreement with human judgments made with the full benchmark evidence by 0.6--5.9 percentage points, whereas the effects of adding thumbnails range from $-4.4$ to $+3.9$ percentage points. In held-out evaluations, the Value Router, which learns the value of additional context from human vote shares, improves agreement over a learned baseline router by 0.78 percentage points while reducing metadata acquisition and model calls. The Peer Disagreement Gate uses disagreement between models to guide evidence acquisition and improves agreement by 3.60 percentage points over a training-free baseline that acquires context when the moderating model reports ambiguity, at greater context access and model use.

We make three contributions. First, we formulate context-dependent moderation as a selective acquisition problem and evaluate agreement with human judgments, context access, and model use separately. Second, we introduce \benchname{}, a benchmark with controlled human annotation conditions and model responses at each evidence level. Third, we show how additional context changes human and model judgments and develop two methods for deciding when to acquire it. In both methods, the moderating model supplies the final judgment. These results provide a basis for evidence-aware, data-minimizing inference in AI-assisted moderation.

\section{Related Work}
\label{sec:related}

\paragraph{Context-sensitive and multimodal moderation.}
Conversational and social context can change toxicity annotations and predictions, although context-aware models do not consistently outperform text-only systems \cite{pavlopoulos2020toxicity,xenos2021context}. Missing context also contributes to annotation disagreement and confusion between abusive language, mention, irony, and casual profanity \cite{bourgeade2024humans,zhou2023cobra,lopez2025context}. Commonsense reasoning and multimodal learning offer ways to interpret affect and social behavior \cite{cambria2026senticnet,pmlr-v306-ong26a}. Recent conjoint experiments show that multimodal language models can respond to changes in textual and visual cues in ways similar to humans, while retaining demographic and lexical biases \cite{davidson2026multimodal}. Context-insensitive moderation can contribute to overblocking and unequal treatment of expression \cite{gorwa2020algorithmic,oliva2020content}. Existing multimodal harm and video-centered benchmarks generally treat all available modalities as fixed inputs \cite{kiela2020hateful,maity2024toxvidlm,jo2025metaharm}. \benchname{} uses real parent-video evidence and treats when to access this evidence as part of the moderation task.

\paragraph{Selective acquisition and data-minimizing inference.}
Selective prediction studies when a model should return a prediction or abstain \cite{geifman2019selectivenet}. Our approach instead considers how much evidence a model needs before making a judgment. It is closely related to active feature acquisition and adaptive retrieval, which determine when additional features or external information are useful \cite{melville2004active,janisch2019costly,ghosh2023difa,jiang2023flare,asai2024selfrag}. Research on data minimization also studies how to reduce the information used during inference while maintaining predictive performance \cite{goldsteen2022data}. Cascaded video moderation systems route difficult cases to more expensive multimodal models to reduce computation \cite{wang2025filter}. Our approach instead decides when to access additional user-generated content. We evaluate context access and model calls separately.

\paragraph{Disagreement as an acquisition signal.}
Differences between model predictions are widely used to measure uncertainty in ensembles \cite{lakshminarayanan2017simple}. Multiple models can improve predictions through discussion and aggregation \cite{du2023improving}, and disagreement between models can help identify predictions that need further verification \cite{gorbett2026crossmodel}. The Peer Disagreement Gate uses disagreement to decide whether additional evidence is needed. The peer model informs this decision, while the moderating model supplies the final judgment.

\section{\benchname{}: Task and Benchmark Design}
\label{sec:design}

\paragraph{Task and evidence ladder.}
Let $x$ denote the comment to be moderated. Its parent video provides additional evidence that may help interpret the comment. We organize this evidence into three nested levels. The text level $e_T(x)$ contains only the comment; the metadata level $e_M(x)$ adds the parent video's title, channel, category, duration, and description; and the bundle level $e_B(x)$ further adds the thumbnail:
\begingroup
\small
\begin{equation}
e_T(x)\subset e_M(x)\subset e_B(x).
\label{eq:evidence_ladder}
\end{equation}
\endgroup
The comment remains fixed across all three levels, with the bundle as the final evidence level.

At each evidence level $k\in\{T,M,B\}$, the moderating model $m$ returns a prediction $\hat y_k^m(x)$ in the four-label space $\mathcal{Y}=\mathcal{D}\cup\mathcal{N}$, where $\mathcal{D}=\{\texttt{toxic},\texttt{non-toxic}\}$ and $\mathcal{N}=\{\texttt{ambiguous},\texttt{unscorable}\}$. The labels in $\mathcal{D}$ are decisive. \texttt{Ambiguous} indicates that the available evidence is insufficient to make a clear judgment. \texttt{Unscorable} indicates that the comment cannot be assessed under the task definition.

At the text and metadata levels, an acquisition policy $\pi$ either returns the current prediction or acquires the next level of evidence. Let $R_\pi(x,m)\in\{T,M,B\}$ and $\hat y_\pi^m(x)=\hat y_{R_\pi(x,m)}^m(x)$ denote the final evidence level and prediction, respectively. A peer model may guide evidence acquisition, but only the moderating model supplies the final judgment.

\paragraph{Human labels and bundle-condition reference.}
Human annotation uses the same four labels. Each evidence condition receives three independent judgments, with disjoint annotator groups across conditions for the same comment. Annotation packets are randomized, model outputs and toxicity-screening scores are hidden, and annotators see only the evidence assigned to their condition.

Each condition receives a final label by majority vote, with blinded adjudication when needed. Inter-annotator reliability, measured by Fleiss' $\kappa$, ranges from .783 to .831 across evidence conditions in the representative sample and from .863 to .869 in the confirmation samples.

Let $a_{B,j}(x)\in\mathcal{Y}$ denote the label assigned to comment $x$ by the $j$th primary annotator under the bundle condition, $j\in\{1,2,3\}$. The vote share for label $y$ is
\begingroup
\small
\begin{equation}
p_B(y\mid x)
=
\frac{1}{3}
\sum_{j=1}^{3}
\mathbf{1}\{a_{B,j}(x)=y\}.
\label{eq:bundle_vote_share}
\end{equation}
\endgroup
Let $y_B(x)$ denote the final bundle-condition label. 
We use $y_B(x)$ as an operational reference for model and policy evaluation, as the bundle contains all evidence included in the benchmark. The vote distribution $p_B(y\mid x)$ represents the support of the three primary bundle-condition annotators for label $y$.

\paragraph{Sampling frame and study samples.}
Because platform moderation decisions are not directly observable, we use longitudinal rehydration to identify comments that became unavailable. Using the YouTube Research API, we re-query identifiers from an earlier collection of approximately 200{,}000 comments and identify comments that are no longer retrievable at follow-up. Retaining items with the metadata and thumbnails required by the evidence ladder and applying toxicity-based screening yields an eligible frame of 42{,}648 comments from 13{,}095 videos, spanning 543 channels and 14 content categories.

Comments may become unavailable through actions by the commenter, video uploader, or platform. We use later unavailability only as a sampling criterion. Toxicity scores guide screening, stratification, and sampling, while human annotations provide the reference labels.

We construct five comment- and video-disjoint samples, summarized in Table~\ref{tab:study_design}. The representative sample is drawn without replacement within strata defined by toxicity-score band and video category. Higher-score bands are sampled at higher rates because they are less common. We use sampling weights to account for unequal sampling rates across strata and sampling waves. The context-enriched sample includes more comments with unclear referents, quotations, identity references, threats, profanity, sarcasm, or banter. It is used to study context-dependent cases and develop acquisition policies, not to measure population-level prevalence.

\begin{table}[t]
\centering
\small
\renewcommand{\arraystretch}{1.05}
\begin{tabular*}{\columnwidth}
{@{\extracolsep{\fill}}l r c r@{}}
\toprule
Sample & $N$ & Human ann. & Judgments \\
\midrule
Representative & 500 & T/M/B & 4{,}500 \\
Enriched & 500 & T/B & 3{,}000 \\
Validation & 200 & T/M/B & 1{,}800 \\
Target confirmation & 400 & T/M/B & 3{,}600 \\
Peer confirmation & 1{,}000 & B & 3{,}000 \\
\midrule
Total & 2{,}600 & -- & 15{,}900 \\
\bottomrule
\end{tabular*}
\caption{Study samples and annotation scale.}
\label{tab:study_design}
\end{table}

The validation sample evaluates the initial Outcome Router, while the two confirmation samples evaluate the Value Router and Peer Disagreement Gate, respectively. The peer-confirmation sample spans 611 previously unused parent videos and receives only bundle-condition annotations.

\paragraph{Model responses and offline evaluation.}
For each comment, we record responses from all five models at all three evidence levels before evaluating the acquisition policies, yielding 39{,}000 responses. These records allow us to evaluate different acquisition policies using the same model responses. Each policy selects which evidence to access and returns the prediction at its final evidence level. In deployment, models would receive only the evidence selected by the acquisition policy.

\paragraph{Evaluation measures.}
For each moderating model $m$ and comparison $c$, let $S_{m,c}$ contain comments with a defined bundle-condition reference and complete model responses. All policies within a comparison are evaluated on the same $S_{m,c}$. We retain \texttt{ambiguous} and \texttt{unscorable} as valid model outputs and exclude missing or invalid responses.

We first compute a weighted average within each model and then average equally across the five models. Let $\mathcal{M}$ denote the set of five models and $w_x$ the sampling weight for comment $x$, with $w_x=1$ for unit-weighted samples. For any model--comment quantity $g(x,m)$, define
\begingroup
\small
\begin{equation}
\mathbb{E}_{w,c}[g]
=
\frac{1}{|\mathcal{M}|}
\sum_{m\in\mathcal{M}}
\frac{
\sum_{x\in S_{m,c}} w_x g(x,m)
}{
\sum_{x\in S_{m,c}} w_x
}.
\end{equation}
\endgroup

The primary outcome is four-way exact agreement with the final bundle-condition label:
\begingroup
\small
\begin{equation}
\operatorname{Agr}_B(\pi;c)
=
\mathbb{E}_{w,c}
\left[
\mathbf{1}\{\hat y_\pi^m(x)=y_B(x)\}
\right].
\end{equation}
\endgroup

We report metadata and thumbnail acquisition rates separately:
\begingroup
\small
\begin{align}
q_M(\pi;c)
&=
\mathbb{E}_{w,c}
\left[
\mathbf{1}\{R_\pi(x,m)\in\{M,B\}\}
\right],
\\
q_I(\pi;c)
&=
\mathbb{E}_{w,c}
\left[
\mathbf{1}\{R_\pi(x,m)=B\}
\right].
\end{align}
\endgroup
Here, $q_M$ is the proportion of decisions that access metadata, and $q_I$ is the proportion that additionally access the thumbnail. Because the thumbnail follows metadata, $q_I(\pi;c)\leq q_M(\pi;c)$.

Let $n_\pi(x,m)$ denote the number of model calls, including peer calls where applicable. The average number of model calls is
\begingroup
\small
\begin{equation}
\bar{n}(\pi;c)
=
\mathbb{E}_{w,c}
\left[
n_\pi(x,m)
\right].
\end{equation}
\endgroup

\section{Selective Acquisition Policies}
\label{sec:policies}

A router uses the information available at the current evidence level to choose between two actions: \textsc{stop} or \textsc{acquire}. All three policies have two acquisition gates: one after reading the comment to decide whether to acquire metadata, and one after reading the metadata to decide whether to acquire the thumbnail. Self-Ambiguity acquires evidence when the moderating model returns an ambiguous judgment. The Value Router learns when additional evidence is useful, while the Peer Disagreement Gate also uses the judgment of a fixed peer model. In all cases, only the moderating model supplies the final judgment.

\paragraph{Self-Ambiguity.}
At each evidence level $k\in\{T,M\}$, Self-Ambiguity acquires additional evidence only when the moderating model returns \texttt{ambiguous}:
\begingroup
\small
\begin{equation}
\pi^{\mathrm{amb}}_k(x,m)
=
\begin{cases}
\textsc{acquire},
  & \hat y_k^m(x)=\texttt{ambiguous},\\
\textsc{stop},
  & \text{otherwise}.
\end{cases}
\end{equation}
\endgroup
The policy requires neither training nor a second model. An \texttt{unscorable} prediction ends the acquisition process because the comment cannot be assessed under the task definition.

\paragraph{Vote-Share Value Router.}
Additional evidence can improve agreement with bundle-condition human judgments even when the moderating model returns a decisive label. We compare two learned routers that use a single moderating model.

The Outcome Router is our learned baseline. At each gate, it predicts whether continuing along the downstream policy will turn a mismatch into a match with $y_B(x)$, turn a match into a mismatch, or leave agreement unchanged. It acquires additional evidence when the predicted probability of improvement minus that of deterioration exceeds a threshold selected on development data.

The Value Router modifies the text gate by replacing these three discrete outcomes with a graded target based on human vote shares. Recall that $p_B(y\mid x)$ is the fraction of the three primary bundle-condition annotators who assigned label $y$. Let $r_{\mathrm{cont}}(x,m)\in\{M,B\}$ denote the final evidence level reached after acquiring metadata and following the frozen Outcome Router at the metadata level. The values of stopping and continuing are
\begingroup
\small
\begin{align}
V_{\mathrm{stop}}(x,m)
&=
p_B\!\left(\hat y_T^m(x)\mid x\right),\\
V_{\mathrm{cont}}(x,m)
&=
p_B\!\left(
\hat y_{r_{\mathrm{cont}}(x,m)}^m(x)\mid x
\right),\\
\Delta_T(x,m)
&=
V_{\mathrm{cont}}(x,m)-V_{\mathrm{stop}}(x,m).
\end{align}
\endgroup
A positive $\Delta_T(x,m)$ means that continuing leads to a prediction supported by more annotators under the bundle condition than stopping at the text level.

Before acquiring metadata, the router uses only information available from the comment and the moderating model's response at the text level. The feature vector $\phi_T(x,m)$ includes the model's predicted label and verbalized confidence, whether it reports that the current context is sufficient, whether it recommends acquiring more context, rationale length, and comment features such as length and punctuation. It contains no information derived from metadata or thumbnails. A pooled ridge regression model predicts $\widehat{\Delta}_T(x,m)=f_\theta\!\left(\phi_T(x,m)\right)$, and metadata is acquired when $\widehat{\Delta}_T(x,m)>\tau$.

The model and threshold are selected on development data grouped by parent video and fixed before held-out evaluation. Human votes and predictions at later evidence levels are used only to construct the training targets and are not available to the router at inference time. The metadata-to-thumbnail decision follows the frozen Outcome Router, which uses a TabPFN scorer shared across moderating models~\cite{hollmann2025tabpfn}. The Value Router requires no calls to a second model.

\paragraph{Peer Disagreement Gate.}
Signals from the moderating model may fail to identify cases in which it is confident in a prediction that disagrees with human judgments. The Peer Disagreement Gate assigns each moderating model $m$ a fixed peer model $s(m)$. Whenever the text or metadata level is reached, both models independently assess the same available evidence. The peer can trigger evidence acquisition, but only the moderating model determines the final label.

Decisive disagreement at evidence level $k$ is defined as
\begingroup
\small
\begin{equation}
d_k^m(x)
=
\mathbf{1}\left\{
\hat y_k^m(x),\,\hat y_k^{s(m)}(x)\in\mathcal{D}
\;\wedge\;
\hat y_k^m(x)\neq\hat y_k^{s(m)}(x)
\right\}.
\end{equation}
\endgroup
The gate acquires additional evidence when the moderating model returns \texttt{ambiguous} or when the two models return opposite decisive labels:
\begingroup
\small
\begin{equation}
\pi^{\mathrm{peer}}_k(x,m)
=
\begin{cases}
\textsc{acquire},
  & \hat y_k^m(x)=\texttt{ambiguous},\\
\textsc{acquire},
  & d_k^m(x)=1,\\
\textsc{stop},
  & \text{otherwise}.
\end{cases}
\end{equation}
\endgroup
Ambiguous or unscorable peer predictions do not count as decisive disagreement. Both models are queried at the text level and, if metadata is acquired, at the metadata level. Only the moderating model is queried at the bundle level. The average number of model calls is $\bar{n}=1+q_M+q_I$ for a single-model policy and $\bar{n}=2+2q_M+q_I$ for the Peer Disagreement Gate.

\section{Evaluation Protocol}
\label{sec:evaluation}

\paragraph{Analysis plan and models.}
RQ1 studies changes in human judgments in the representative probability sample and uses the context-enriched sample to study context-dependent cases. We compare judgments under the text and bundle conditions and track label changes across all three evidence levels. RQ2 compares fixed evidence levels and adaptive baselines across all five models in the representative sample. RQ3 evaluates learned and peer-assisted acquisition policies on separate held-out samples.

We evaluate five open-weight multimodal models: Gemma 4 31B \cite{gemma4}, Qwen3.6-35B-A3B \cite{qwen36}, Mistral Small 3.2 \cite{mistralsmall32}, Llama 4 Scout \cite{llama4}, and Nemotron 3 Nano Omni 30B-A3B \cite{nemotron3omni}. All models are hosted locally because the comments and parent-video evidence are governed research data. Each model acts as the moderating model in turn and receives the same task definition and output schema at every evidence level.

\paragraph{Policy development and held-out comparisons.}
The Outcome and Value Routers are developed on the representative and context-enriched samples, pooling training examples across models and grouping development folds by parent video. For the Outcome Router, we compare regularized logistic regression, LightGBM~\cite{ke2017lightgbm}, and TabPFN~\cite{hollmann2025tabpfn}. For the Value Router, we compare pooled value heads with separate heads for individual models. The selected Outcome Router uses a TabPFN scorer shared across models. The selected Value Router uses a pooled ridge value head at the text gate and the same TabPFN scorer at the metadata gate. All preprocessing steps, trained routers, and thresholds are fixed before held-out evaluation.

For the Peer Disagreement Gate, Gemma4 serves as the fixed peer for the other four models, while Qwen3.6 serves as the peer for Gemma4. We select this mapping on development data, where Gemma4 and Qwen3.6 achieve the highest text-only agreement, and fix it before evaluation on the peer-confirmation sample.

The validation sample compares the initial Outcome Router with Self-Ambiguity. The target-confirmation sample compares the Value and Outcome Routers, and the peer-confirmation sample compares the Peer Disagreement Gate with Self-Ambiguity. Policy selection is completed before accessing the reference labels of the held-out sample.

\paragraph{Baselines and controls.}
The static baselines use comment text only, always acquire metadata, or always acquire the bundle. Self-Ambiguity is the training-free adaptive baseline, and the Outcome Router is the learned baseline for the Value Router.

A matched-random control preserves a policy's metadata and thumbnail acquisition rates but randomly selects which comments receive additional evidence. An oracle based on recorded model responses selects the least costly evidence level whose prediction matches the bundle-condition reference. Comments for which no prediction matches the reference remain mismatches.

\paragraph{Metrics and statistical analysis.}

For the confirmation analyses, we report a contextual exposure index $C_E(\pi)=q_M(\pi)+2q_I(\pi)$, which assigns one unit to metadata access and two additional units to thumbnail access.

Probability samples use their prespecified sampling weights, while the context-enriched sample is unit-weighted. Policy differences are paired at the model--comment level, with 95\% confidence intervals calculated from 5{,}000 bootstrap replicates clustered by parent video.

The primary outcome of each confirmation comparison is the weighted difference in bundle-reference agreement, averaged equally across the five models. The Peer Disagreement Gate is considered to improve agreement over Self-Ambiguity when the lower bound of the two-sided 95\% confidence interval exceeds zero. Results for individual models are descriptive.

All differences and derived quantities are calculated using unrounded values. Agreement differences are weighted, while counts of individual prediction changes are unweighted. Matched-random controls are evaluated using their Monte Carlo randomization distributions.

\section{Results}
\label{sec:results}

\subsection{RQ1: Context Changes Human Judgments in Both Directions}
\label{sec:human_results}

RQ1 draws on 4{,}500 judgments over 500 comments from 450 parent videos. Among 486 comments with defined final labels at all three evidence levels, the text and bundle labels differ for a weighted 6.4\% of comments (95\% CI: 4.1--9.1). Direct reversals between \texttt{toxic} and \texttt{non-toxic}
occur for a weighted 2.9\%, with eight cases in each direction. The weighted percentage of comments labeled \texttt{ambiguous} falls from 5.1\% under the text condition to 3.8\% under the bundle condition. Parent-video evidence can therefore shift judgments both toward and away from toxicity.

\begin{figure}[t]
\centering
\includegraphics[width=0.7\columnwidth]
{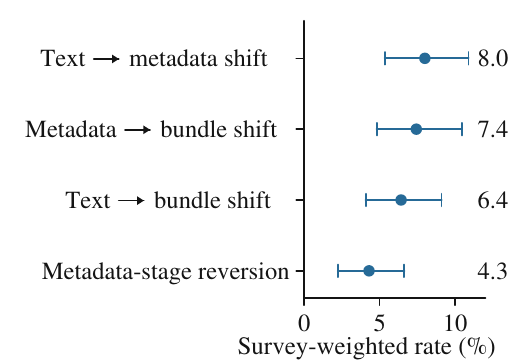}
\caption{Human label-change rates across evidence levels.
Error bars show 95\% confidence intervals from bootstrap
resampling clustered by parent video.}
\label{fig:human_dynamics}
\end{figure}

Figure~\ref{fig:human_dynamics} shows that comparing only the text and bundle conditions misses changes at the metadata level. The weighted label-change rates are 8.0\% from text to metadata and 7.4\% from metadata to bundle, compared with 6.4\% from text to bundle. For 4.3\% of comments with defined labels at all three evidence levels, judgments change after metadata is added but return to
their original labels after the thumbnail is shown. Additional evidence can therefore reverse earlier interpretations.

In the context-enriched sample, 21.6\% of the 487 comments with defined text and bundle labels receive different labels under the two conditions. Among direct reversals between \texttt{toxic} and \texttt{non-toxic}, 96 comments change from toxic to non-toxic, compared with two in the opposite direction.

An analysis of 23 label changes in the representative sample identifies four mechanisms: clarifying who or what the comment refers to (10 cases), reconsidering whether an expression is toxic (6), recognizing domain or genre conventions (4), and supporting multilingual interpretation (3). These findings illustrate how missing context can contribute to over-moderation, under-moderation, and unresolved judgments.

\subsection{RQ2: Additional Evidence Is Not Consistently Beneficial
Across Models}
\label{sec:model_results}

RQ2 evaluates 2{,}445 model--comment pairs across 489 comments and five models, comprising 7{,}335 recorded responses. Table~\ref{tab:model_results} reports weighted agreement with bundle-condition human judgments at each evidence level.

\begin{table}[t]
\centering
\small
\renewcommand{\arraystretch}{1.08}
\begin{tabular*}{\columnwidth}
{@{\extracolsep{\fill}}lrrrrr@{}}
\toprule
Model & T & M & B & $\Delta_I$ & Orc. \\
\midrule
Gemma4
& 87.6 & \textbf{90.3} & 89.9 & $-0.4$ & 93.6 \\
Qwen3.6
& 82.8 & 83.4 & \textbf{87.3} & $+3.9^{*}$ & 90.3 \\
Mistral
& 79.5 & 82.7 & \textbf{84.2} & $+1.4$ & 89.5 \\
Llama4
& 81.6 & \textbf{82.5} & 78.1 & $-4.4^{*}$ & 89.4 \\
Nemotron
& 75.8 & \textbf{81.7} & 78.2 & $-3.5^{*}$ & 86.0 \\
\bottomrule
\end{tabular*}
\caption{Weighted bundle-reference agreement (\%).
Bold marks the best fixed evidence level; $\Delta_I=B-M$;
$^{*}$ indicates that the 95\% CI excludes zero.
Orc.\ denotes the oracle based on recorded model responses.}
\label{tab:model_results}
\end{table}

Metadata improves bundle-reference agreement for all five models by 0.6--5.9 percentage points over text-only inference. The effects of adding thumbnails vary across models, ranging from $-4.4$ to $+3.9$ percentage points. For three of the five models, agreement is lower under the bundle condition than under the metadata condition.

Across models, 1.1--4.2\% of predictions change after metadata is added but return to their original labels after the thumbnail is shown, compared with 4.3\% for human judgments. Comparing only the text and bundle conditions misses these changes in both human and model judgments.

Self-Ambiguity acquires metadata for 2.9--10.4\% of comments and thumbnails for 0.2--5.1\% across the five models. For all five models, Self-Ambiguity achieves higher agreement than expected under rate-matched random acquisition. The oracle based on recorded model responses achieves agreement 3.0--11.3 percentage points higher than always acquiring the bundle, indicating the potential for further improvement through selective acquisition.

\begin{table*}[t]
\centering

\begin{minipage}[t]{0.40\textwidth}
\centering
\small
\textbf{(a) Stagewise supervision}

\renewcommand{\arraystretch}{0.96}
\begin{tabular*}{\linewidth}
{@{\extracolsep{\fill}}llrr@{}}
\toprule
Text gate & Metadata gate & $\mathrm{Agr}_B$ & $C_E$ \\
\midrule
Outcome & Outcome
& 84.86 & .1095 \\
\textbf{Value} & \textbf{Outcome}
& \textbf{84.90} & \textbf{.0990} \\
Outcome & Value
& 84.36 & .0732 \\
Value & Value
& 84.41 & .0748 \\
\bottomrule
\end{tabular*}
\end{minipage}
\hfill
\begin{minipage}[t]{0.56\textwidth}
\centering
\small
\textbf{(b) Peer-routing structure}

\renewcommand{\arraystretch}{0.96}
\begin{tabular*}{\linewidth}
{@{\extracolsep{\fill}}lr@{}}
\toprule
Peer design & $\Delta\mathrm{Agr}_B$ (pp) \\
\midrule
\textbf{Fixed peer}
& $\mathbf{+1.78}$ $[1.05,2.56]$ \\
CV peer
& $+1.45$ $[.75,2.21]$ \\
Selective consultation
& $+1.43$ $[.75,2.20]$ \\
Four-peer committee
& $+1.29$ $[.60,2.05]$ \\
Distilled selector
& $+0.51$ $[.13,.92]$ \\
\midrule
Random map
& $+1.00$ $[.30,1.71]$ \\
Shuffled pairing
& $-0.23$ $[-1.25,.75]$ \\
\bottomrule
\end{tabular*}
\end{minipage}

\caption{Development comparisons:
(a) stagewise supervision, reporting agreement (\%) and
contextual exposure, and (b) peer-routing designs and
controls. Panel (b) reports agreement changes relative
to Self-Ambiguity; brackets denote 95\% CIs.}
\label{tab:development_ablations}
\end{table*}

\begin{table*}[t]
\centering

\begin{minipage}[t]{0.49\textwidth}
\centering
\small

\textbf{(a) Target-side confirmation}\\
400 comments, 310 videos, 2{,}000 pairs
\vspace{1mm}

\setlength{\tabcolsep}{2.5pt}
\renewcommand{\arraystretch}{1.06}
\begin{tabular*}{\linewidth}
{@{\extracolsep{\fill}}lrrrrr@{}}
\toprule
Policy & $\mathrm{Agr}_B$ & $q_M$ & $q_I$ & $C_E$ & Calls \\
\midrule
Outcome Router
& 84.49 & .134 & .002 & .139 & 1.136 \\
\textbf{Value Router}
& 85.27 & .114 & .007 & .127 & 1.121 \\
Self-Ambiguity
& 86.70 & .104 & .047 & .198 & 1.151 \\
\bottomrule
\end{tabular*}

\vspace{1mm}
\parbox{\linewidth}{%
\small
Primary contrast: Value $-$ Outcome =
$+0.78$ pp.}
\end{minipage}
\hfill
\begin{minipage}[t]{0.47\textwidth}
\centering
\small

\textbf{(b) Peer-assisted confirmation}\\
1{,}000 comments, 611 videos, 5{,}000 pairs
\vspace{1mm}

\setlength{\tabcolsep}{2.5pt}
\renewcommand{\arraystretch}{1.06}
\begin{tabular*}{\linewidth}
{@{\extracolsep{\fill}}lrrrrr@{}}
\toprule
Policy & $\mathrm{Agr}_B$ & $q_M$ & $q_I$ & $C_E$ & Calls \\
\midrule
Self-Ambiguity
& 83.41 & .066 & .029 & .124 & 1.095 \\
\textbf{Peer Gate}
& 87.01 & .172 & .100 & .371 & 2.444 \\
\bottomrule
\end{tabular*}

\vspace{1mm}
\parbox{\linewidth}{%
\small
Primary contrast: Peer $-$ Self-Amb. =
$+3.60$ pp.}
\end{minipage}

\caption{Independent confirmation results:
(a) target-side routing and (b) peer-assisted routing.
Agreement ($\mathrm{Agr}_B$) is reported as a percentage.
Bold marks the policy under evaluation in each panel.
Comparisons are within panels.}
\label{tab:confirmed_results}
\end{table*}

\subsection{RQ3: Held-Out Evaluations Reveal Distinct
Agreement--Resource Trade-offs}
\label{sec:policy_results}

We first select single-model and peer-assisted acquisition policies on development data and then evaluate them on separate held-out confirmation samples.

\paragraph{Policy selection on development data.}
We compare Outcome and Value supervision at both acquisition gates. Value/Outcome is the only configuration that achieves both higher agreement and lower contextual exposure than Outcome/Outcome, and is selected for target-side confirmation (Table~\ref{tab:development_ablations}, panel (a)).

Among five peer-routing designs and two controls, the fixed-peer gate achieves the largest agreement gain over Self-Ambiguity ($+1.78$ percentage points). Random peer mapping yields a smaller gain, while shuffling the pairings between comments and peer predictions removes the observed improvement. These results support the use of disagreement between models on the same comment as a signal for evidence acquisition. We select the fixed-peer design for held-out evaluation (panel (b)).

\paragraph{Held-out target-only comparison.}
On the target-confirmation sample, the Value Router improves bundle-reference agreement over the Outcome Router by 0.78 percentage points (95\% CI: 0.30--1.34), while reducing metadata acquisition, contextual exposure, and the average number of model calls (Table~\ref{tab:confirmed_results},
panel (a)). It changes 16 predictions from mismatches to matches with the human reference and four from matches to mismatches.

To compare the two routers at similar resource levels, we vary acquisition thresholds in a separate analysis after the confirmation evaluation. The Value Router improves agreement over the Outcome Router by 0.41 percentage points (95\% CI: 0.13--0.78) at nearly equal model calls and by 0.40 percentage points (95\% CI: 0.20--0.66) at nearly equal contextual exposure.

Self-Ambiguity achieves higher agreement but accesses thumbnails more often. Among the 24 model--comment pairs where Self-Ambiguity matches the human reference and the Value Router does not, Self-Ambiguity reaches the bundle level in 22 cases. The metadata-to-thumbnail gate therefore offers an opportunity to improve single-model acquisition.

\begin{figure}[t]
\centering
\includegraphics[width=0.7\columnwidth]
{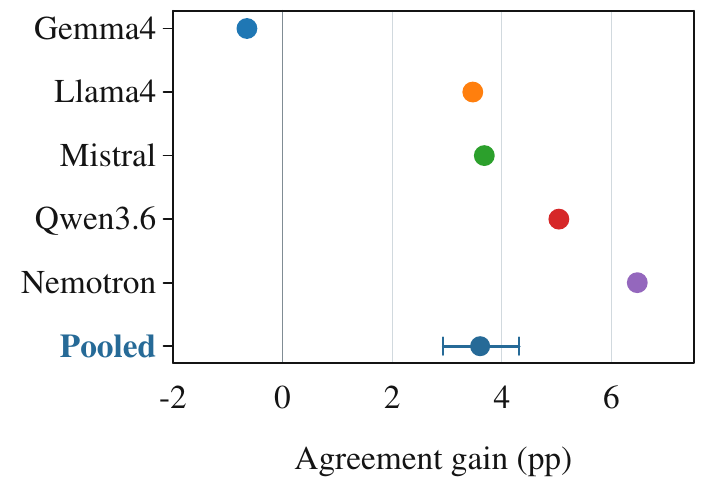}
\caption{Peer Gate gains over Self-Ambiguity. Only the pooled result is confirmatory.}
\label{fig:confirmation_results}

\end{figure}

\paragraph{Held-out peer-assisted comparison.}
On the peer-confirmation sample, the Peer Disagreement Gate improves agreement over Self-Ambiguity by 3.60 percentage points (95\% CI: 2.93--4.32), meeting the prespecified superiority criterion. It changes 210 predictions from mismatches to matches with the human reference and 35 from matches to mismatches. Four of five models gain 3.47--6.47 percentage points (Figure~\ref{fig:confirmation_results}).

After the confirmation evaluation, we compare all 20 possible model--peer pairs on the peer-confirmation sample. Agreement gains over Self-Ambiguity are positive for 17 of these pairs. The selected peer mapping improves agreement over choosing a peer uniformly from the other four models by 1.30 percentage points (95\% CI: 0.92--1.69), with fewer model calls and lower contextual exposure.

The matched-random control acquires metadata and thumbnails at the same rates as the Peer Disagreement Gate but randomly selects which comments receive additional evidence. The Peer Disagreement Gate achieves agreement 3.38 percentage points above the random-allocation mean (Monte Carlo tail probability $=.0001$).

Compared with Self-Ambiguity, the Peer Disagreement Gate reduces toxic predictions on comments with a non-toxic human reference by 3.51 percentage points (95\% CI: 2.82--4.23) and non-toxic predictions on comments with a toxic human reference by 5.43 percentage points (95\% CI: 3.84--7.16).

These agreement gains come with greater resource use. Compared with Self-Ambiguity, the Peer Disagreement Gate increases metadata acquisition from 6.57\% to 17.22\%, thumbnail acquisition from 2.91\% to 9.96\%, and the average number of model calls from 1.095 to 2.444 per decision.

\section{Conclusion and Limitations}
\label{sec:discussion}

\paragraph{Conclusion and implications.}
Our results do not support either text-only or always-on multimodal moderation as a universal default. Parent-video context can change human judgments in either direction, and its usefulness varies across evidence levels and models. The three acquisition policies offer different trade-offs between agreement, context access, and model calls. Self-Ambiguity limits context access without training. The Value Router improves agreement over the Outcome Router while reducing metadata acquisition and model calls. The Peer Disagreement Gate improves agreement over Self-Ambiguity and reduces both directions of disagreement between toxic and non-toxic predictions and human labels, while requiring more context and model calls.

In moderation workflows, acquisition policies could help control context access and model calls, record which evidence was accessed and whether a peer model was used, and direct ambiguous or unscorable predictions to human reviewers. Selective context acquisition thus provides a practical basis for evidence-aware, data-minimizing, and auditable AI-assisted moderation.

\paragraph{Limitations.}
We evaluate moderation policies offline using real YouTube comments. The bundle-condition label serves as an operational human reference, not as ground truth or an actual platform moderation decision. The weighted results apply to the studied sampling frame. Future work could extend the evidence ladder to include transcripts, audio, and full videos. Acquisition rates measure context access rather than formal privacy loss, and model calls do not capture actual deployment costs.

\section*{Ethics Statement}
The study received institutional ethics approval. Comments were collected while publicly accessible. All reported model evaluations used locally hosted open-weight models.

\section*{Acknowledgments}
This collaboration arose from a research visit to Singapore supported
by the OMINO project (Overcoming Multilevel INformation Overload),
funded by the European Union's Horizon Europe programme under the
Marie Sk\l{}odowska-Curie Actions (Grant Agreement No.~101086321). The work is also supported by the AI Catalyst Grant (2027) awarded by Nanyang Technological University (NTU) Singapore.

\bibliography{references}

\end{document}